\documentclass[letterpaper,twocolumn,10pt]{article}

\PassOptionsToPackage{dvipsnames}{xcolor}
\usepackage{usenix-2020-09}

\usepackage{mathptmx}
\usepackage{microtype}
\usepackage{xspace}
\usepackage{amsmath,amssymb}

\usepackage{graphicx}
\usepackage{xcolor}
\usepackage{tikz}

\usepackage{booktabs}
\usepackage{multirow}
\usepackage{makecell}
\usepackage{adjustbox}
\usepackage{tabularx}
\usepackage{array}

\usepackage[font=small]{caption}
\usepackage{subcaption}

\usepackage{enumitem}
\usepackage{algorithm}
\usepackage{listings}

\definecolor{algcomment}{HTML}{B85C78}
\definecolor{algnumber}{HTML}{888888}

\lstdefinelanguage{GraftPseudo}{
    morekeywords={for,in,if,parallel},
    morecomment=[l]{//},
    morecomment=[s]{/*}{*/},
    sensitive=true
}

\lstdefinestyle{cadence}{
    language=GraftPseudo,
    basicstyle=\ttfamily\footnotesize,
    keywordstyle=\bfseries,
    commentstyle=\color{algcomment}\bfseries,
    numbers=left,
    numberstyle=\tiny\color{algnumber},
    numbersep=6pt,
    numberblanklines=true,
    xleftmargin=1.5em,
    columns=fullflexible,
    keepspaces=true,
    showstringspaces=false,
    breaklines=true,
    breakatwhitespace=true,
    tabsize=4
}

\graphicspath{{figs/}}

\newcommand{\sys}{Graft}
\newcommand{\ie}{\textit{i.e.},\xspace}

\newcommand{\para}[1]{%
    \par\addvspace{2pt}%
    \noindent\textit{#1}\xspace
}

\DeclareRobustCommand{\circled}[1]{%
    \tikz[baseline=(c.base)]{%
        \node[
            draw,
            circle,
            inner sep=0.3pt,
            font=\scriptsize
        ] (c) {#1};
    }%
}
\renewcommand{\textcircled}[1]{\circled{#1}}

\begin{document}

\title{\sys{}: Scaling Gaussian Splatting Training through Gradient Factorization}

\author{
    {\rm Sungju Kim$^{1}$,
    Seongtae Bang$^{2}$,
    Minho Kim$^{2}$,
    Jeasuk Woo$^{1}$,
    Daehoon Kim$^{1}$}\\[4pt]
    $^{1}$Yonsei University \quad
    $^{2}$DGIST
}
\date{}

\maketitle

\begin{abstract}
Host offloading enables 3D Gaussian Splatting (3DGS) training beyond GPU memory capacity by storing appearance parameters (81\% of all Gaussian parameters) and their optimizer states in host memory. However, full-gradient transfers and coarse-grained synchronization leave the GPU compute-idle for 79.8\% and 48.8\% of a training step in GS-Scale (batch size 1) and CLM (batch size 8), respectively, on a 28.2M-Gaussian scene. We present \sys{}, a host-offloading system that aligns gradient representation and scheduling with the per-primitive dependencies of sparse 3DGS training. \sys{} reduces each per-view appearance gradient from 48 to 6 FP32 values and fuses gradient reconstruction with host optimizer updates to reduce host memory traffic. It further overlaps host updates with backward computation and first-use appearance restoration with the subsequent forward pass. Across six scenes with up to 39.4M Gaussians, \sys{} achieves geometric-mean throughput speedups of $3.27\times$ over GS-Scale and $1.87\times$ over CLM at matched batch sizes, without stale updates or changes to optimizer semantics, while maintaining comparable GPU memory usage and rendering quality.
\end{abstract}
\section{Introduction}
\label{sec:intro}

3D Gaussian Splatting (3DGS)~\cite{kerbl20233dgs} has emerged as a leading representation for high-quality, real-time novel view synthesis in applications such as virtual reality and digital twins. Rather than encoding a scene in compact neural weights~\cite{mildenhall2020nerf, muller2022instant}, 3DGS models it as a large collection of explicit Gaussian primitives rendered via differentiable rasterization. 
Training adjusts each Gaussian's geometry and view-dependent appearance to reproduce images captured from different viewpoints. Scaling this explicit representation to large scenes can require tens of millions of Gaussians~\cite{kerbl2024hierarchical, lin2024vastgaussian, liu2024citygaussian, liu2025citygaussianv2}, each carrying its own parameters, gradients, and optimizer states. For example, with FP32 Adam~\cite{kingma2015adam}, these states occupy 944 bytes per Gaussian. A scene with 40 million Gaussians therefore requires 37.8\,GB for training state alone, before accounting for rendering intermediates, placing substantial pressure on GPU memory capacity.

Most of this memory footprint comes from appearance parameters. In 3DGS, these parameters are spherical harmonic (SH) coefficients that describe how a Gaussian's color varies with viewing direction. They account for approximately 81\% of all Gaussian parameters. Recent systems relieve this GPU memory pressure by offloading these coefficients and their optimizer states to host memory.
This saves GPU memory but introduces CPU updates and host--GPU transfers into the training pipeline: the GPU sends SH gradients to the CPU, which must update the coefficients and return them for subsequent GPU use. 
To reduce these overheads, CLM~\cite{zhao2026clm} exploits parameter reuse across views within a batch to reduce redundant transfers and overlaps host updates with GPU computation, thereby reducing GPU stalls caused by offloading.
GS-Scale~\cite{lee2026gsscale} exploits visibility sparsity to reduce immediate CPU work by deferring updates for Gaussians invisible in the current view. 
These techniques reduce offloading overhead, but substantial GPU compute-idle time remains. On a scene with 28.2 million Gaussians, the GPU executes no compute kernel for 48.8\% of each training step with CLM at batch size 8 and 79.8\% with GS-Scale at batch size 1.

Two main factors contribute to these GPU stalls. First, systems such as CLM and GS-Scale reduce redundant transfers or defer updates, but still communicate full SH gradients. 
Transferring these gradients consumes host--GPU bandwidth, while reading them alongside parameters and optimizer states adds to the host-memory bandwidth demand and prolongs bandwidth-limited Adam updates. Second, although these systems overlap host updates with GPU computation, synchronization remains coarse-grained. 
For example, gradient transfers begin only after a view's SH gradients have been generated, even when some Gaussians' reconstruction inputs are ready earlier. This delays host processing and can lead to GPU stalls. During forward, coarse-grained synchronization can delay SH-independent GPU operations or make an earlier view wait for parameter preparation needed only by later views.

These limitations motivate us to revisit what host updates require and when their results are needed. Our key observation is that each Gaussian's SH gradient admits a compact factorized representation, whose inputs can become ready before a view's backward pass finishes, while its updated SH parameters are needed only at their first use in the next batch. 
Specifically, instead of computing and transferring a full per-view SH gradient vector for each Gaussian on the GPU, we can transfer its much smaller color gradient and viewing direction, from which the host can reconstruct the SH gradient. 
Reconstructing gradients directly within host Adam also eliminates writing them to an intermediate host-memory buffer and reading them back for the update. 
This trades additional host computation for reduced transfer and memory traffic, which can shorten offloaded work when host updates are memory-bandwidth-bound. 

Beyond reducing data movement, we can further overlap host work 
with GPU computation by exploiting when gradient reconstruction 
inputs become available and when updated SH coefficients are needed.
During backward, the inputs required to reconstruct each Gaussian's 
SH gradient can become ready before the backward pass of the entire 
view completes. 
Transferring these inputs as they become ready allows host processing to overlap with the remaining backward computation within the same view.
During the next forward pass, updated SH coefficients are not 
required until SH evaluation. Thus, once the GPU has updated its 
resident non-SH parameters, it can begin SH-independent operations 
while host updates continue.
Moreover, since each view requires only the SH coefficients it uses, preparing these coefficients in order of first use allows earlier views to render while the host prepares coefficients needed only by later views.
Together, these opportunities extend CPU--GPU overlap into both 
the current backward pass and the next forward pass, reducing GPU 
stalls caused by host work.

Building on these observations, we propose \sys{}, a host-offloading system for large-scale 3DGS training. First, \sys{} uses factorized gradients to reduce both host--GPU communication and host-memory traffic by avoiding full SH gradients as an intermediate representation. 
For each Gaussian and view, the SH gradient is an outer product of the SH basis values and the RGB color gradient. 
Because the viewing direction determines the basis values, \sys{} represents the gradient using just six FP32 values: a three-dimensional viewing direction and a three-component color gradient. We call this compact representation a \emph{factorized gradient}. 
In the 3DGS configuration we target, these six values determine all 48 SH-gradient components, reducing the gradient payload from 192\,B to 24\,B per Gaussian per view, excluding indexing metadata. 
The host reconstructs and sums the batch's contributions directly within Adam, using the resulting gradients without writing and rereading a full-gradient buffer. 
Together, these changes shorten transfers and bandwidth-limited host updates, reducing the work that can stall the GPU. This benefit is not limited to host offloading: reconstructing gradients directly within a GPU optimizer also avoids writing and rereading full SH gradients in GPU memory. 
Thus, the same representation can reduce memory traffic and intermediate storage even in GPU-only training.

Second, \sys{} reduces GPU stalls by scheduling GPU-to-host gradient transfers according to each Gaussian's readiness and host-to-GPU parameter preparation according to its first use. 
During backward, it tracks completion of the tiles contributing to each Gaussian and transfers ready factorized gradients while the GPU continues processing the view. 
It prioritizes inputs from each Gaussian's last contributing view, enabling host Adam updates as soon as all of that Gaussian's batch contributions have arrived. 
During the next forward pass, the GPU begins SH-independent operations after updating its non-SH parameters, while host updates continue. 
After completing the previous batch's updates, the host restores and transfers SH coefficients in the order Gaussians are first used in the next batch. 
Each view can begin SH evaluation once its required coefficients arrive, overlapping its rendering with host preparation of coefficients needed only by later views.

We implement \sys{} on top of the CLM runtime and gsplat. Across six large-scale scenes containing up to 39.4 million Gaussians, \sys{} achieves geometric-mean end-to-end training throughput speedups of 3.27$\times$ over GS-Scale at batch size 1 and 1.87$\times$ over CLM at matched batch sizes, while maintaining comparable GPU memory usage and rendering quality. 
We also evaluate factorized gradients with fused reconstruction in GPU-only training. 
Across the evaluated 3DGS, 2DGS, and 4DGS configurations, this combination improves throughput by 8.0--24.1\% over the corresponding deferred-update or SelectiveAdam baseline and reduces peak allocated GPU memory by 1.6--5.3\,GB.

\begin{figure*}[t]
    \centering
    \includegraphics[width=1.0\textwidth]{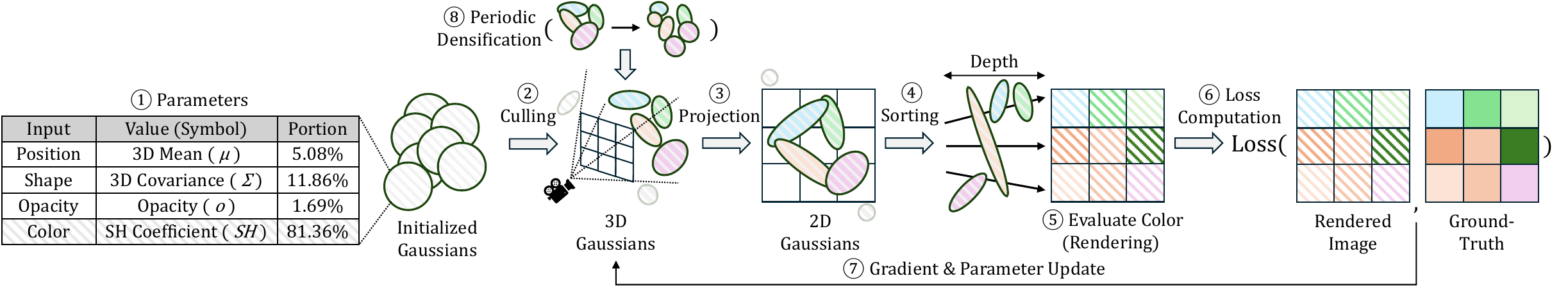}
    \caption{Overview of 3DGS training. The forward pass projects Gaussians and composites their view-dependent colors into an image. The backward pass propagates the image loss to the Gaussian parameters. Periodic densification adjusts the set of Gaussians throughout training.}
    \label{fig:3dgs-overview}
\end{figure*}

\begin{figure*}[t]
    \centering
    \includegraphics[width=0.8\textwidth]{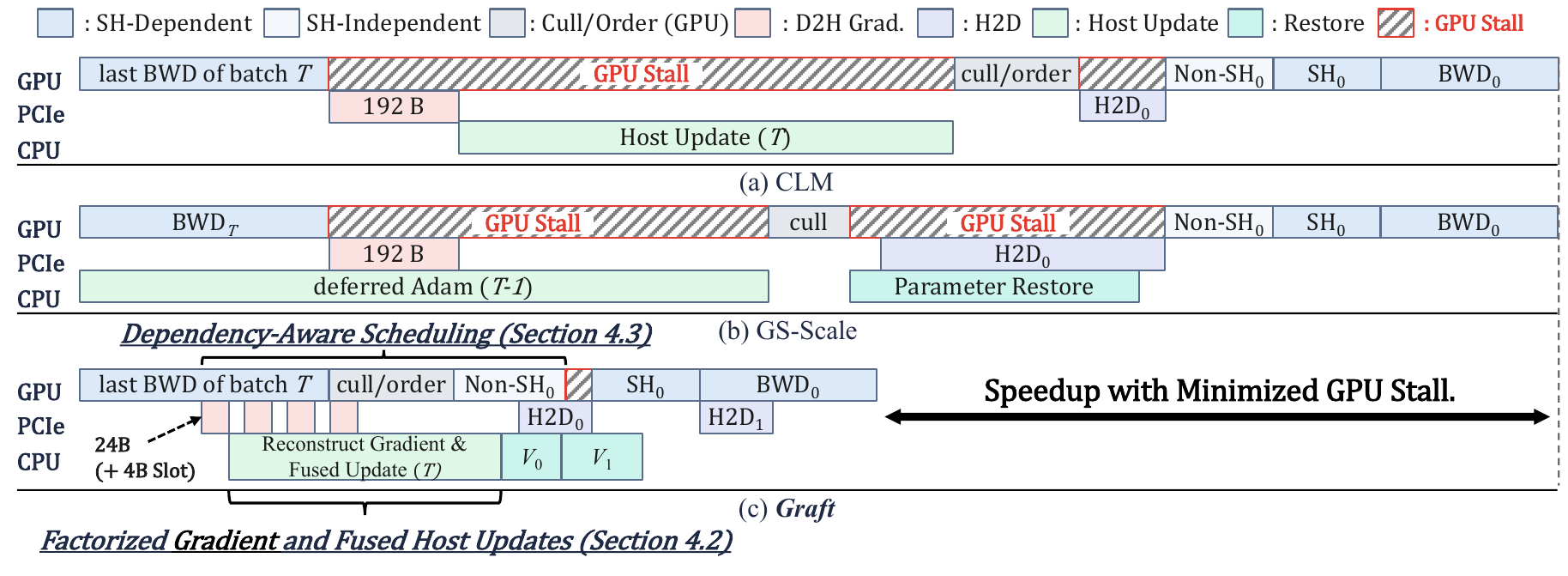}
    \caption{Comparison of host-offloaded 3DGS training pipelines. Each timeline shows the boundary between batches $T$ and $T+1$. In (c), $V_b$ denotes the Gaussians first accessed by view~$b$ of the next batch (\S\ref{sec:design-interbatch}).}
    \label{fig:intro}
\end{figure*}

\section{Background}
\label{sec:background}

\subsection{3D Gaussian Splatting Training}
\label{sec:bg-3dgs}

3DGS~\cite{kerbl20233dgs} represents a 3D scene as a collection of explicit Gaussian primitives that can be rendered from different camera viewpoints. During training, the parameters of these Gaussians are optimized to minimize the difference between rendered and ground-truth images through differentiable rasterization. Figure~\ref{fig:3dgs-overview} illustrates the overall training process of 3DGS.

\para{Gaussian Representation.}
Each Gaussian stores two groups of parameters (\textcircled{1}): non-SH parameters that describe its geometry and opacity, and SH coefficients that describe its view-dependent color. The non-SH parameters consist of 11 scalar values for position, scale, rotation, and opacity. 
The SH coefficients consist of 48 scalar values (16 per RGB channel for SH up to degree 3). With FP32 Adam~\cite{kingma2015adam}, storing each scalar parameter together with its gradient and two optimizer moments requires 16\,B. Consequently, SH-related tensors account for 768\,B of the 944\,B training state per Gaussian ($\approx$81\%).

\para{Forward and Backward Passes.}
Given a camera view, the forward pass first performs frustum culling to discard Gaussians outside the camera frustum (\textcircled{2}) and projects the remaining Gaussians onto the 2D image plane (\textcircled{3}).
The projected Gaussians are assigned to overlapping screen tiles and sorted by depth within each tile (\textcircled{4}).
All these operations depend only on non-SH parameters.
The renderer then evaluates the SH basis functions at each Gaussian's viewing direction and computes its view-dependent color from a weighted sum of the resulting basis values, using the SH coefficients as weights.
These colors are composited via alpha blending to produce the rendered image (\textcircled{5}).
The rendered image is compared with the ground-truth image to compute the loss (\textcircled{6}), which is then propagated back to the Gaussian parameters (\textcircled{7}).
During backward rasterization, each Gaussian's color gradient (\texttt{dColor}), a three-component gradient with respect to its RGB color, is computed by accumulating contributions from all screen tiles it overlaps.
Backpropagation through SH color evaluation then computes the SH coefficient gradients (\texttt{dSH}) using the color gradient and the corresponding SH basis values.
Adam uses the resulting SH and non-SH gradients to update the Gaussian parameters.
Periodically, 3DGS clones, splits, and prunes Gaussians (\textcircled{8}), dynamically changing the set of Gaussians and their associated training states.

\subsection{Host-Offloaded 3DGS Training}
\label{sec:bg-offload}

Scaling 3DGS to tens of millions of Gaussians improves rendering quality at the cost of memory.
For example, on Rubble, increasing the number of Gaussians from 11.2M to 40.4M improves PSNR from 26.28 to 27.28\,dB~\cite{zhao2025grendel}, but increases the memory footprint of Gaussian training states alone from 10.6\,GB to 38.1\,GB with FP32 Adam. This makes large-scale 3DGS training prone to out-of-memory (OOM) failures on commodity GPUs.
Because SH coefficients and their optimizer states dominate memory usage while each view accesses only a small subset of Gaussians, both CLM~\cite{zhao2026clm} and GS-Scale~\cite{lee2026gsscale} offload SH coefficients and their optimizer states to host memory.
During training, the GPU fetches only the SH coefficients required for rendering and transfers their gradients back to the host for optimizer updates.
The two systems exploit different Gaussian access patterns.

\para{CLM with Intra-Batch Reuse.} CLM builds on Grendel's multi-view training~\cite{zhao2025grendel}, processing multiple views sequentially as micro-batches before a single optimizer step.
To reduce redundant parameter transfers, CLM exploits intra-batch SH coefficient reuse by ordering views via a traveling salesperson problem (TSP) formulation that maximizes visibility overlap between consecutive micro-batches.
CLM also overlaps host optimizer updates with GPU computation by updating Gaussians whose gradient contributions are complete while the GPU processes subsequent micro-batches (Figure~\ref{fig:intro}a).

\para{GS-Scale with Inter-Batch Sparsity.} GS-Scale targets single-view training ($B=1$), exploiting inter-batch visibility sparsity by deferring optimizer updates for invisible Gaussians.
Because non-zero Adam moments can still modify parameters even with zero gradients, GS-Scale tracks deferred batches and restores parameters using a lookup table (LUT) when Gaussians become visible again.
Parameter forwarding then makes the restored parameters available to the GPU before host optimizer updates complete (Figure~\ref{fig:intro}b).
\section{Motivation and Opportunities}
\label{sec:motivation}

\begin{figure}[t]
    \centering
    \includegraphics[width=0.9\columnwidth]{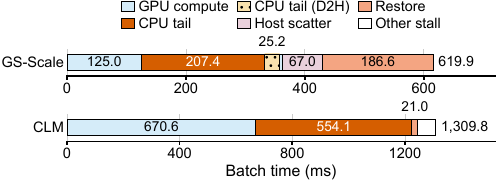}
    \caption{Batch execution time on Rubble with 28.2M Gaussians.
    GPU stall denotes time during which no compute kernel executes
    on the GPU. The number at the end of each bar gives the total
    batch execution time in milliseconds.}
    \label{fig:mot-batch}
\end{figure}

Despite exploiting intra-batch parameter reuse and inter-batch
sparsity, existing host-offloading systems still suffer from
substantial GPU stalls.
Figure~\ref{fig:mot-batch} shows the batch execution time
breakdown on Rubble with 28.2M Gaussians.
The GPU remains compute-idle for 79.8\% of total batch time
in GS-Scale ($B=1$) and 48.8\% in CLM ($B=8$).
Exposed host optimizer execution (CPU tail) accounts for
33.5\% and 42.3\% of total batch time, respectively.
Deferral reduces host optimizer work but does not remove it,
because deferred parameters must still be restored before rendering.
GS-Scale serializes this restoration with the forward pass,
adding another 30.1\% of batch time to the critical path.

These observations motivate us to revisit the dataflow underlying
host-offloaded 3DGS training. Although existing systems exploit
primitive-level access patterns, they retain two characteristics
of layer-centric offloading: transferring materialized gradients
produced by GPU operators and synchronizing GPU and host execution
at coarse operator or batch boundaries.
This dataflow overlooks the primitive-level structure of 3DGS
computation, where both the information required for optimizer
updates and the associated producer--consumer dependencies are
defined on a per-Gaussian basis. We examine how these properties
expose opportunities to reduce unnecessary data movement
(\S\ref{sec:opp-factorized}) and avoid unnecessary serialization
(\S\ref{sec:opp-scheduling}).

\subsection{Trading Host Computation for Reduced Gradient Traffic}
\label{sec:opp-factorized}

\begin{figure}[t]
    \centering
    \includegraphics[width=0.85\columnwidth]{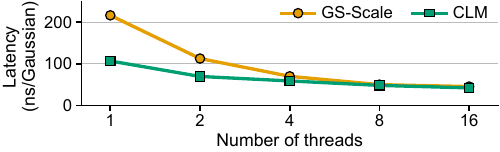}
    \caption{Host update latency per Gaussian
    versus CPU thread count.}
    \label{fig:thread-sensitivity}
\end{figure}

Existing systems use materialized SH gradients as the interface
between GPU backward computation and host optimizer updates.
As described in \S\ref{sec:bg-3dgs}, SH gradient computation
expands a three-component color gradient (\texttt{dColor}) into
48 SH coefficient gradients (\texttt{dSH}) per Gaussian and view.
Both CLM and GS-Scale perform this expansion on the GPU and
transfer SH gradients in their expanded form.
While this avoids additional host arithmetic, each expanded
gradient consists of 48 FP32 values, inflating both PCIe traffic
and the volume of gradient data accessed by the host optimizer.

However, avoiding host arithmetic at the expense of increased data movement is an unfavorable trade-off. Figure~\ref{fig:thread-sensitivity} shows that host optimizer updates exhibit diminishing returns as the number of CPU threads increases: doubling the thread count from 8 to 16 reduces per-Gaussian update latency by only 12.3\% in CLM and 9.2\% in GS-Scale. This limited scaling reflects the memory-bandwidth bottleneck of host optimizer updates~\cite{lee2026gsscale}, indicating that trading additional host arithmetic for reduced memory traffic is favorable.

\para{Factorized Structure of SH Gradients.}
Examining the inputs required for each Gaussian's optimizer
update reveals that transferring materialized SH gradients is
unnecessary; instead, the host can reconstruct them directly.
Let $\boldsymbol{\mu}_i$ denote the position of Gaussian $i$ and
$\mathbf{o}_v$ the camera position for view $v$.
The normalized viewing direction is
$\mathbf{d}_{i,v}=(\boldsymbol{\mu}_i-\mathbf{o}_v)/\|\boldsymbol{\mu}_i-\mathbf{o}_v\|_2$.
For SH up to degree 3, the renderer computes the color of
channel $c$ as
\begin{equation}
    C_{i,v,c}
    =
    \max\left(
        \sum_{k=0}^{15}
        Y_k(\mathbf{d}_{i,v}) S_{i,k,c}
        + 0.5,\; 0
    \right),
    \label{eq:sh-color}
\end{equation}
where $Y_k$ denotes the $k$-th SH basis function and $S_{i,k,c}$
denotes the corresponding SH coefficient.

Let $g_{i,v,c}=\partial L_v/\partial C_{i,v,c}$ denote the color
gradient obtained from backward rasterization, where $L_v$ is the
loss of view $v$, and let $M_{i,v,c}$
denote the binary clamping mask from the forward pass.
With the clamp-adjusted color gradient
$\tilde{g}_{i,v,c}=M_{i,v,c}g_{i,v,c}$, the chain rule gives the
gradient of each SH coefficient as
\begin{equation}
    \frac{\partial L_v}{\partial S_{i,k,c}}
    =
    Y_k(\mathbf{d}_{i,v})\tilde{g}_{i,v,c}.
    \label{eq:sh-vjp}
\end{equation}

Equation~\ref{eq:sh-vjp} expresses the per-view SH gradient as an
outer product of the 16 SH basis values and the three-component
clamp-adjusted color gradient. Because all basis values are fully determined by the three-component viewing direction, the 48 SH gradients can be represented by just six FP32 values, which we call a \emph{factorized gradient}:
\begin{equation}
    \mathcal{F}_{i,v}
    =
    (\mathbf{d}_{i,v},\tilde{\mathbf{g}}_{i,v}).
    \label{eq:factorized-gradient}
\end{equation}
This representation shrinks each per-view gradient from 48 to six
values ($8\times$ smaller) with no mathematical approximation.

\para{Opportunity for Fused Host Updates.}
While transferring factorized gradients reduces PCIe traffic,
materializing expanded SH gradients in host memory before Adam
would still incur the DRAM read and write traffic of a full
gradient tensor.
Because Adam updates are independent across Gaussians, however,
the host can reconstruct and accumulate each Gaussian's gradient
contributions directly inside its Adam update, avoiding an
intermediate full-gradient buffer in DRAM.

Beyond reducing PCIe and host DRAM traffic, factorized gradients
also change when gradients can be offloaded.
Because a Gaussian's factorized gradient can be formed as soon as
its color gradient becomes final, offloading no longer needs to
wait for full SH gradient generation on the GPU---an opportunity
we examine next alongside forward-pass dependencies
(\S\ref{sec:opp-scheduling}).

\subsection{Expanding the Overlap Window via Per-Primitive Dependencies}
\label{sec:opp-scheduling}

\begin{table}[t]
    \centering
    \caption{Per-view gradient timeline on Rubble with 28.2M
    Gaussians, measured in milliseconds from the start of
    backward rasterization. The first four columns after
    the system name report when the indicated fraction of
    color gradients is final. GS-Scale uses $B=1$. CLM uses
    $B=8$, with times averaged over the eight views in a batch.}
    \label{tab:mot-final}
    \footnotesize
    \setlength{\tabcolsep}{3pt}
    \renewcommand{\arraystretch}{1.15}
    \begin{tabular*}{\columnwidth}{
        @{\extracolsep{\fill}}lrrrrrr@{}
    }
        \toprule
        \multirow{2}{*}{System}
        & \multicolumn{4}{c}{Color gradients finalized}
        & \multirow{2}{*}{\makecell[r]{SH grad.\\generation}}
        & \multirow{2}{*}{\makecell[r]{D2H\\start}} \\
        \cmidrule(lr){2-5}
        & 25\% & 50\% & 75\% & 100\% & & \\
        \midrule
        GS-Scale & 6.4 & 11.0 & 17.6 & 24.2 & 58.7 & 273.4 \\
        CLM      & 8.3 & 14.4 & 23.2 & 32.7 & 44.3 & 51.0 \\
        \bottomrule
    \end{tabular*}
\end{table}

\begin{figure}[t]
    \centering
    \begin{subfigure}[t]{0.45\columnwidth}
        \centering
        \includegraphics[width=\linewidth]{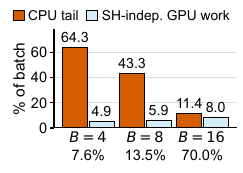}
        \caption{Overlap before the first SH access.}
        \label{fig:mot-boundary-overlap}
    \end{subfigure}\hfill
    \begin{subfigure}[t]{0.45\columnwidth}
        \centering
        \includegraphics[width=\linewidth]{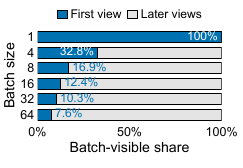}
        \caption{First SH access by view.}
        \label{fig:mot-first-use}
    \end{subfigure}
    \caption{SH dependencies in the next batch on Rubble.
    (a) CLM's exposed host optimizer time (CPU tail) and
    the next batch's SH-independent GPU work, both as
    shares of batch time.
    Percentages below the batch sizes give the fraction
    of the CPU tail that this GPU work could hide.
    (b) Gaussians visible in each batch, grouped by whether
    the first view or a later view first reads their SH
    coefficients.}
    \label{fig:mot-boundary}
\end{figure}

Reducing offloading cost alone is insufficient if offloading
operations remain serialized with GPU computation.
The available overlap window is governed by when gradient
information becomes ready for offloading and when updated
parameters are required by the GPU.
Existing systems enforce these dependencies at coarse operator
or batch boundaries.
However, because each Gaussian participates in only a subset of
screen tiles and camera views, its actual data dependencies need
not align with these boundaries.

\para{Backward Pass.}
Existing systems wait for SH gradient generation to complete
before offloading gradients.
As shown in \S\ref{sec:opp-factorized}, however, the information
required to reconstruct a Gaussian's SH gradient is already
available once its color gradient becomes final.
Within a view, the color gradient of Gaussian $i$ is final as
soon as all screen tiles overlapping that Gaussian have
accumulated their contributions, independent of the remaining
backward computation.

Table~\ref{tab:mot-final} quantifies the gap between
per-Gaussian gradient readiness and actual gradient offloading
on Rubble. In GS-Scale, half of the color gradients are final by
11.0\,ms and all by 24.2\,ms. Yet SH gradient generation
completes at 58.7\,ms, and D2H transfer does not begin until
273.4\,ms because batch $T$ waits for the overlapped host
optimizer update of batch $T-1$ to finish.
CLM exhibits a similar gap: half of the color gradients are
final by 14.4\,ms and all by 32.7\,ms, whereas SH gradients
complete at 44.3\,ms and D2H starts at 51.0\,ms.

These measurements show that existing systems delay gradient
offloading well past the point when per-Gaussian gradients
become final.
Rather than waiting for the entire backward pass to finish,
factorized gradients can be transferred progressively as
individual Gaussians complete their tile accumulations,
overlapping gradient transfers and host updates with ongoing
backward rasterization.

\para{Forward Pass.}
A similar mismatch exists between the synchronization boundaries
of host-side operations and the actual consumption of updated
parameters in the forward pass.
CLM waits for the host optimizer to finish before starting the
next batch, while GS-Scale serializes parameter restoration with
subsequent rendering.
However, the forward pass does not require all updated
parameters at its start.

As described in \S\ref{sec:bg-3dgs}, frustum culling,
projection, tile assignment, and depth sorting do not depend on
SH coefficients (Figure~\ref{fig:3dgs-overview},
\textcircled{2}--\textcircled{4}).
Once the required non-SH parameters are available, these
operations can proceed concurrently with host-side SH parameter
updates and restoration.
On Rubble, this SH-independent GPU work can hide 13.5\% of CLM's
CPU tail at $B=8$ and 70.0\% at $B=16$, assuming full overlap
(Figure~\ref{fig:mot-boundary-overlap}).

Even when forward execution reaches SH-dependent operations, not
all SH coefficients are needed at once.
Within a multi-view batch, views are rendered sequentially, and
each view accesses only the SH coefficients of its visible
Gaussians.
On Rubble at $B=8$, the first view accesses only 16.9\% of the
Gaussians visible across the batch (Figure~\ref{fig:mot-first-use}),
while the remaining 83.1\% are first accessed in later views.

These observations show that the deadline for preparing each
Gaussian's SH coefficients is determined by its first use rather
than a coarse batch-wide barrier.
Respecting these per-Gaussian dependencies allows SH parameter
preparation to overlap with both SH-independent operations and
the rendering of earlier views

\para{Summary of Opportunities.}
The primitive-level structure of 3DGS exposes two complementary
opportunities for efficient offloading: shrinking communication
and host memory traffic through gradient factorization, and
widening the overlap window through per-Gaussian dependency
scheduling.
Exploiting these opportunities jointly reduces total offloading
work while hiding the remaining host execution and transfers
behind GPU computation.
\section{\texorpdfstring{\sys{}}{Graft} Design}
\label{sec:design}

\subsection{Overview}
\label{sec:design-overview}

\sys{} redesigns the offloading dataflow and execution
schedule around the per-Gaussian dependencies identified
in \S\ref{sec:motivation}.
It builds on CLM's intra-batch parameter
reuse~\cite{zhao2026clm} and GS-Scale's deferred
updates~\cite{lee2026gsscale}.
The GPU holds non-SH parameters and active SH coefficients
for the current batch, while the host keeps all SH
coefficients, their optimizer moments, and deferred-step counters.

\begin{figure}[t]
    \centering
    \includegraphics[width=\linewidth]
        {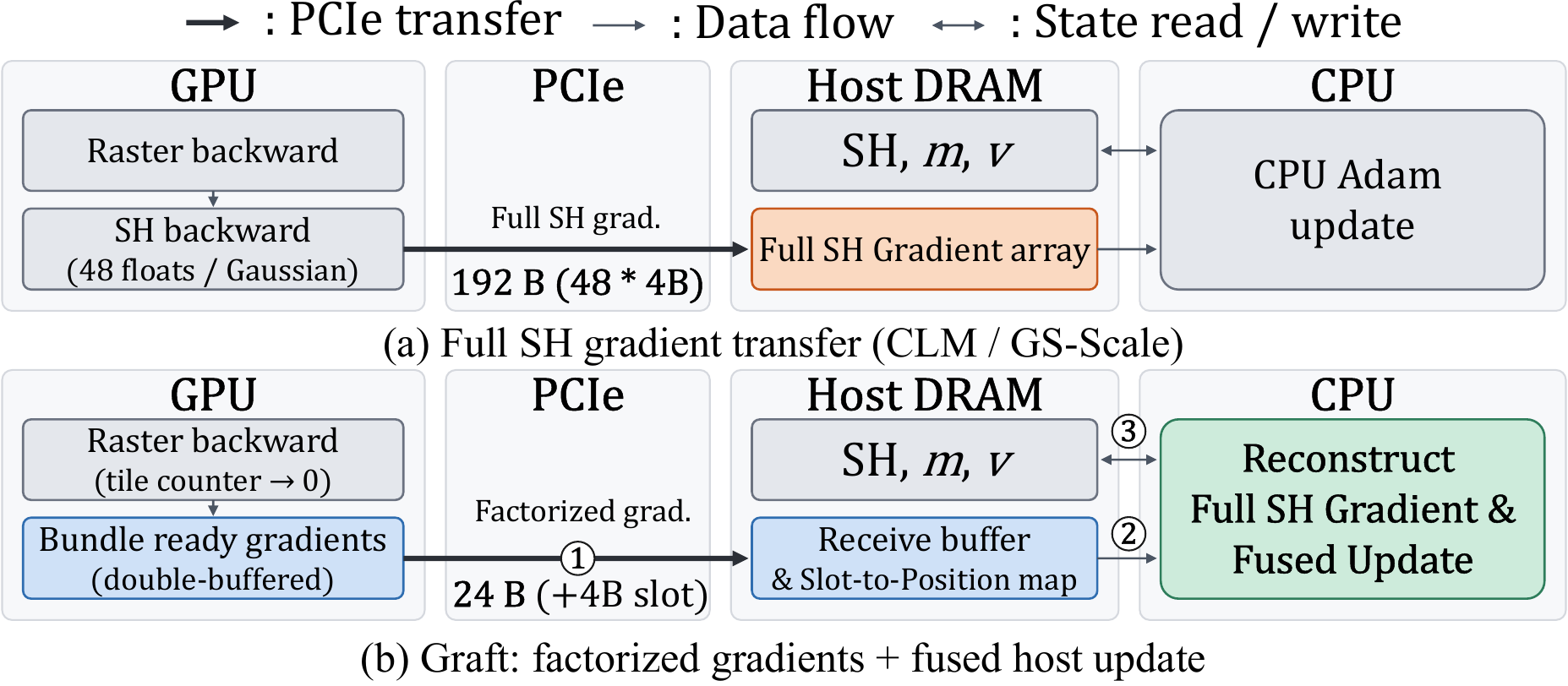}
    \caption{SH gradient offloading and host update dataflow in (a) existing systems and (b) \sys{}.}
    \label{fig:design-overview}
\end{figure}

\para{Redesigning the Offloading Dataflow
(\S\ref{sec:design-factorized}).}
\sys{} offloads factorized gradients instead of full SH
gradients and reconstructs them within host Adam updates, reducing PCIe and host DRAM traffic (Figure~\ref{fig:design-overview}).

\para{Dependency-Aware Scheduling
(\S\ref{sec:design-scheduling}).}
Figure~\ref{fig:intro}c shows the pipeline across batches
$T$ and $T{+}1$.
\sys{} progressively offloads gradients and executes host
updates during backward rasterization. The GPU starts the SH-independent portion of the next forward pass while the host completes the remaining updates.
The host then restores and transfers SH coefficients in
first-use order, overlapping them with GPU execution.

\subsection{Redesigning the Offloading Dataflow}
\label{sec:design-factorized}

\subsubsection{Factorized Gradient Offloading}
\label{sec:design-factorization}

To reduce both GPU backward work and PCIe gradient traffic,
\sys{} offloads compact factorized gradients instead of
materialized full SH gradients (Figure~\ref{fig:design-overview}).
Whereas existing systems run SH backward on the GPU to
produce 48-float (192\,B) SH gradients
(Figure~\ref{fig:design-overview}a), \sys{} transfers
only the six-float (24\,B) representation in
Equation~\ref{eq:factorized-gradient}, comprising the
normalized viewing direction $\mathbf{d}_{i,v}$ and the
clamp-adjusted color gradient $\tilde{\mathbf{g}}_{i,v}$
(Figure~\ref{fig:design-overview}b, \textcircled{1}).
Because forming these factors requires no access to SH
coefficients, the GPU skips full SH gradient generation
and computes only the viewing-direction gradients needed
for position updates.

\begin{table}[t]
    \centering
    \caption{PCIe gradient transfer per batch.
    $U$ is the number of distinct visible Gaussians and
    $R \ge U$ is the number of visible Gaussian--view pairs.
    Payloads consist of SH and opacity for GS-Scale,
    SH for CLM, and factorized gradients for \sys{}.}
    \label{tab:transfer-units}
    \footnotesize
    \setlength{\tabcolsep}{2.5pt}
    \renewcommand{\arraystretch}{1.15}
    \begin{tabular*}{\columnwidth}{
        @{\extracolsep{\fill}}lcccr@{}
    }
        \toprule
        & & \multicolumn{2}{c}{Metadata (B)} & \\
        \cmidrule(lr){3-4}
        System & Payload (B) & Slot/pair & ID/Gauss.
        & Total (B) \\
        \midrule
        GS-Scale & 196/pair   & -- & -- & $196R$ \\
        CLM      & 192/Gauss. & -- & -- & $\ge 192U$ \\
        \sys{}   & 24/pair    & 4  & 4  & $28R+4U$ \\
        \bottomrule
    \end{tabular*}
\end{table}

\para{Communication Cost.}
Unlike existing systems that transfer gradients in a fixed order determined by batch visibility, \sys{} offloads gradients dynamically as they become ready (\S\ref{sec:design-stream}). Because this arrival order is not predetermined, the host cannot infer which Gaussian or view an incoming gradient belongs to from its position alone. To resolve this, \sys{} attaches lightweight indexing metadata (Table~\ref{tab:transfer-units}): a 4\,B \emph{slot index} per Gaussian--view pair to group a Gaussian's per-view gradients, and a 4\,B \emph{row ID} once per visible Gaussian to identify which Gaussian to update in host memory.

Including this metadata, \sys{} transfers $(28R+4U)$\,B per batch.
In single-view training ($R=U$), factorization always reduces D2H
traffic, transferring $32/196$ of GS-Scale's $196R$\,B (an 83.7\%
reduction).
In multi-view training, however, because \sys{} sends one
factorized gradient per view rather than a single GPU-accumulated
gradient per Gaussian, the D2H benefit holds up to an upper bound
on intra-batch reuse $R/U$: even against an idealized lower bound
of $192U$\,B (full GPU-side accumulation with one transfer per
visible Gaussian), \sys{} transfers less data whenever
$R/U < 188/28 \approx 6.7$.

\subsubsection{Fused Gradient Reconstruction and Update}
\label{sec:design-reconstruction}

Transferring factorized gradients shrinks PCIe traffic, but
materializing expanded SH gradients in host memory before Adam
would still incur the DRAM read and write traffic of a full
gradient tensor. To avoid this, \sys{} fuses gradient reconstruction and accumulation directly into the host Adam update
(Figure~\ref{fig:design-overview}b).
Let $\mathcal{V}_i$ denote the set of views that access
Gaussian~$i$.
For a batch of $B$ views with mean-reduced loss
$L=\frac{1}{B}\sum_v L_v$, the batch gradient for SH coefficient
$S_{i,k,c}$ is
\begin{equation}
    G_{i,k,c} =
    \frac{1}{B}
    \sum_{v\in\mathcal{V}_i}
        Y_k(\mathbf{d}_{i,v})\,\tilde{g}_{i,v,c},
    \label{eq:sh-reconstruction}
\end{equation}
where the denominator $B$ reflects the full batch mean even when
Gaussian~$i$ is visible in only a subset of views.

Because Adam updates are independent across Gaussians, each host
thread reconstructs and consumes one Gaussian's gradients without
writing an intermediate full-gradient array to DRAM.
Specifically, a thread gathers the Gaussian's factorized gradients
from the receive buffer via indirect indexing
(\textcircled{2}, \S\ref{sec:design-stream}), evaluates the SH
basis for each contributing view, and accumulates the 48-element
gradient in a thread-private accumulator kept in registers or L1
cache.
It then divides the accumulated gradient by $B$ and updates the
Gaussian's SH coefficients and optimizer moments ($\mathbf{m}, \mathbf{v}$) directly
in host DRAM (\textcircled{3}).

\subsection{Dependency-Aware Scheduling}
\label{sec:design-scheduling}

\subsubsection{Pipelining Gradient Production and Consumption}
\label{sec:design-stream}

\begin{figure}[t]
    \centering
    \includegraphics[width=0.85\columnwidth]
        {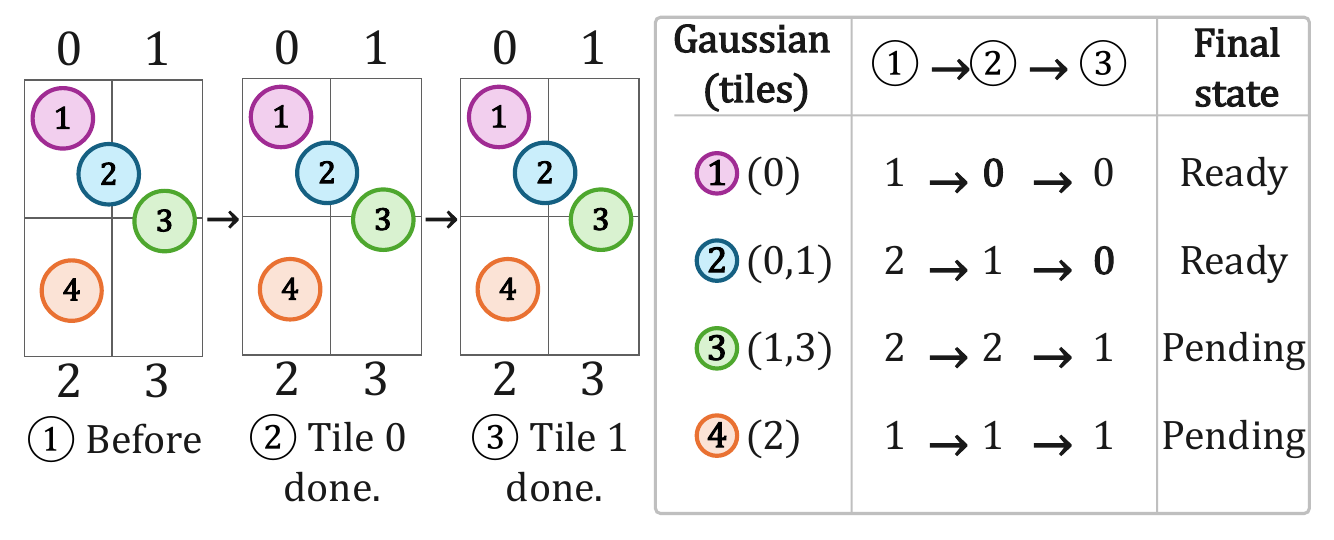}
    \caption{Per-Gaussian color-gradient readiness during
    backward rasterization.}
    \label{fig:sol2-readiness}
\end{figure}

\para{Gradient Readiness.}
To start offloading before backward rasterization finishes, \sys{}
tracks when each Gaussian's color gradient becomes final.
Each Gaussian maintains a counter initialized to its number of
assigned screen tiles, and each tile decrements the counter after
accumulating its contribution.
As soon as the counter reaches zero, the Gaussian's factorized
gradient is ready to be formed and offloaded without waiting for
the remaining backward work.
In Figure~\ref{fig:sol2-readiness}, Gaussian~1 becomes ready as
soon as tile~0 finishes, whereas Gaussian~2 waits for both tile~0
and tile~1.

\begin{figure}[t]
    \centering
    \begin{subfigure}{0.8\linewidth}
        \centering
        \includegraphics[width=\linewidth]{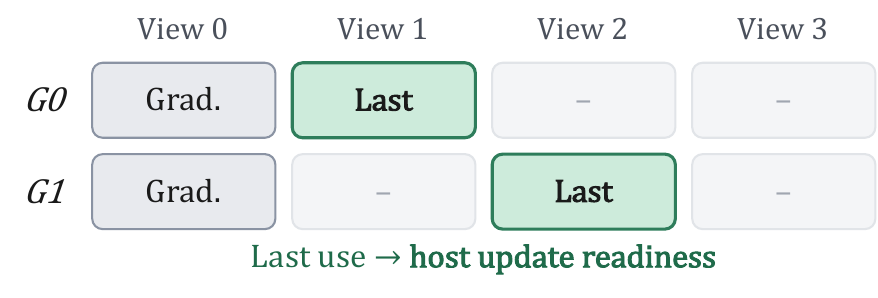}
        \caption{Last-use-prioritized gradient offloading.}
        \label{fig:sol2-last-use}
    \end{subfigure}
    \\
    \begin{subfigure}{0.8\linewidth}
        \centering
        \includegraphics[width=\linewidth]{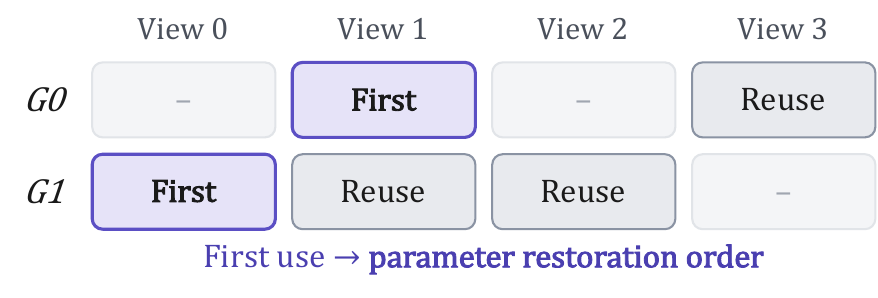}
        \caption{First-use-ordered SH restoration.}
        \label{fig:sol2-first-use}
    \end{subfigure}
    \caption{Visibility-aware scheduling of gradient
    offloading and SH restoration across views.}
    \label{fig:sol2-last-first}
\end{figure}

\para{Last-Use-Prioritized Offloading.}
In multi-view (\ie batched) training, a finalized per-view
gradient can trigger a host Adam update only if it comes from the
Gaussian's last contributing view in the batch.
\sys{} uses the batch visibility bitmap to identify these
\emph{last-use} Gaussians for the current view.
In Figure~\ref{fig:sol2-last-first}a, Gaussians $G_0$ and $G_1$
receive their final contributions in views~1 and~2, respectively,
so their view-0 gradients cannot yet trigger host updates.

\sys{} therefore prioritizes last-use gradients for early
offloading during backward rasterization, while deferring
intermediate-view transfers until backward completes.
Ready gradients are grouped into bundles to amortize transfer
overhead and double-buffered to overlap extraction with PCIe
transfer.
Once preceding micro-batch gradients have arrived and been
indexed, each incoming last-use bundle lets the host immediately
execute fused Adam for its Gaussians.

\para{Decoupling Gradient Arrival from Consumption.}
\label{sec:design-organization}
Because gradients arrive in dynamic readiness order rather than
grouped by Gaussian, physically reorganizing payloads on the host
would add extra DRAM traffic. \sys{} avoids this by indexing
received gradients indirectly.
Using the batch visibility bitmap, each Gaussian is assigned a
contiguous range of logical slots---one per contributing view---and
the GPU attaches the corresponding slot index $s_{i,v}$ to each
factorized gradient.
As shown in Figure~\ref{fig:design-overview}b, the host appends
arriving gradients to the receive buffer $\texttt{Recv}$ in
arrival order and maintains a slot-to-position map $\texttt{Pos}$
that maps each logical slot $s_{i,v}$ to its physical position
$r$ in the buffer (\ie $\texttt{Pos}[s_{i,v}]=r$).
Fused Adam then gathers all contributing gradients of a Gaussian
via $\texttt{Recv}[\texttt{Pos}[s]]$ over its logical slot range,
avoiding extra data movement in host DRAM.

\subsubsection{Extending Overlap Across Batch Boundaries}
\label{sec:design-interbatch}

\para{SH-Independent Forward Execution.}
Even with early backward offloading, host updates can extend past
GPU backward computation (Figure~\ref{fig:intro}c).
\sys{} hides this remaining tail by starting SH-independent
operators of the next forward pass early.
Specifically, frustum culling, projection, tile assignment, and
depth sorting do not depend on SH coefficients.
Once GPU-resident non-SH parameters are updated, \sys{} runs these
operators for batch $T{+}1$ concurrently with the host's remaining
updates for batch~$T$, while culling also identifies the Gaussians
visible in each upcoming view.

\para{First-Use-Ordered Restoration.}
Rather than restoring all required SH coefficients before the
first view, \sys{} schedules restoration and H2D transfers in
first-use order.
Let $\mathcal{G}_b$ denote the set of Gaussians accessed by
micro-batch $b$ of batch $T{+}1$.
The disjoint first-use sets
$V_b=\mathcal{G}_b\setminus\bigcup_{j<b}\mathcal{G}_j$ partition
all Gaussians visible in the batch; in
Figure~\ref{fig:sol2-last-first}b, Gaussian~$G_1$ belongs to $V_0$
and Gaussian~$G_0$ to $V_1$.
The host restores and transfers each $V_b$ in order, allowing
earlier views to render while preparing SH coefficients for
later views.
Restoration updates host SH coefficients in-place---avoiding
separate restoration buffers---while deferring optimizer moment
decay to the subsequent host Adam update.

\section{Implementation}
\label{sec:impl}

We implement \sys{} on top of the CLM
runtime~\cite{zhao2026clm, clm_gs_artifact}
and gsplat~1.5.3~\cite{ye2025gsplat} using
PyTorch~2.8 and CUDA~12.9.
\sys{} retains CLM's micro-batching, view ordering,
visibility bitmaps, and parameter layout.

\para{Gradient Readiness.}
We extend gsplat's backward rasterization kernel with
per-Gaussian tile counters initialized from tile intersections,
emitting zero-tile Gaussians upfront.
After gradient accumulation, each tile block issues a
device-wide \texttt{\_\_threadfence()} and atomically
decrements its assigned counters, including masked-out tiles.
Threads observing a $1\to 0$ transition append ready IDs into
bundles of up to 65,536 entries (\S\ref{sec:eval-bundle})
using warp-aggregated atomics, and the last writer publishes
each bundle to mapped pinned host memory via
\texttt{\_\_threadfence\_system()}.

\para{Gradient Extraction and Transfer.}
A dedicated host thread releases the Python GIL, polls bundle
readiness flags with acquire loads, and alternates across two
CUDA streams with independent staging buffers.
For each ready bundle, the extraction kernel masks color gradients
using pre-clamp forward colors and packs each factorized gradient
with a 4\,B slot index, plus a 4\,B row ID for last-use bundles.
Intermediate-view transfers and viewing-direction gradient
computation execute on separate streams.
Since H2D latency gates SH evaluation, we retain CLM's
sparse gather for H2D, but use copy engines via
\texttt{cudaMemcpyAsync} for D2H to avoid Streaming Multiprocessor (SM) contention as D2H traffic grows with batch size (\S\ref{sec:eval-comm}).

\para{Fused Host Optimizer and Deferred State.}
To locate each Gaussian's gradient slots without padding,
the GPU densely assigns $n_i=|\mathcal{V}_i|$ contiguous slots
by prefix-summing visibility counts, keeping total slots at
$R$ rather than $N\cdot B$, where $N$ is the total number of Gaussians.
Given the final slot index $s_{\mathrm{last}}$ in the last-use
bundle, the host counts $n_i$ locally from the visibility bitmap
and recovers the starting slot as $s_{\mathrm{last}}-n_i+1$,
avoiding transfer of the GPU-side offset array.
We process bundles in parallel with OpenMP and fuse SH basis
evaluation, L1-resident 48-float accumulation, and Adam updates
using AVX-512/AVX2 FMA, precomputed lane permutations, and
software prefetching for Adam state rows.
To track decoupled SH restoration and moment decay without extra
metadata, we reuse GS-Scale's 8-bit deferred-step counter $\tau$.
Upon restoring SH coefficients after $q$ deferred steps, the host
sets $\tau=-(q+1)$ so the sign marks completed restoration and
$-\tau-1$ records remaining decay steps.
During the fused Adam update, the optimizer applies this deferred
decay and sets $\tau=-1$, which the end-of-batch increment resets to
zero. All outstanding deferred updates are flushed before densification.

\para{Use of AI Assistance.}
We developed \sys{} with the assistance of AI coding agents
(Claude Opus 5 and GPT-6 Sol) for implementation and debugging,
and used them for manuscript editing.
\section{Evaluation}
\label{sec:eval}

We evaluate \sys{}'s end-to-end training performance
(\S\ref{sec:eval-e2e}), isolate speedup sources via ablation and
latency breakdown (\S\ref{sec:eval-comm}), analyze scaling,
communication, and host efficiency (\S\ref{sec:eval-analysis}),
and test generality across platforms and GPU-only training
(\S\ref{sec:eval-generality}).

\subsection{Experimental Setup}
\label{sec:eval-setup}

\begin{table}[t]
    \centering
    \caption{Evaluated scenes. Aerial is MatrixCity SmallCity aerial; $^\dagger$BigCity is used only for scaling
    (Figure~\ref{fig:eval-batch-sweep-b}).}
    \label{tab:datasets}

    \footnotesize
    \setlength{\tabcolsep}{2pt}
    \renewcommand{\arraystretch}{0.96}

    \begin{tabular*}{\linewidth}
        {@{\extracolsep{\fill}}llrrcc@{}}
        \toprule
        \textbf{Dataset} &
        \textbf{Scene} &
        \textbf{Train} &
        \textbf{Test} &
        \textbf{Resolution} &
        \textbf{Factor} \\
        \midrule

        \multirow{2}{*}{Mill-19~\cite{turki2022mega}}
        & Rubble   & 1,657 & 21
        & \multirow{2}{*}{$1152 \times 864$}
        & \multirow{2}{*}{4} \\
        & Building & 1,920 & 20 & & \\

        \midrule

        \multirow{3}{*}{GauU-Scene~\cite{xiong2024gauu}}
        & SZTU  & 1,350 & 150
        & \multirow{3}{*}{$1600 \times 1064$}
        & \multirow{3}{*}{3.4175} \\
        & LFLS  &   995 & 111 & & \\
        & SZIIT & 1,093 & 122 & & \\

        \midrule

        \multirow{2}{*}{MatrixCity~\cite{li2023matrixcity}}
        & Aerial          &  5,621 &   741 & $1600 \times 900$  & 1.2 \\
        & BigCity$^\dagger$ & 51,632 & 9,066 & $1920 \times 1080$ & 1   \\

        \bottomrule
    \end{tabular*}
\end{table}

\para{Workloads and Comparisons.}
We train the six scenes in Table~\ref{tab:datasets} from their
initial point clouds for 200,000 image presentations.
All systems share gsplat~1.5.3 and GS-Scale's periodic
densification recipe~\cite{gsscale_artifact, lee2026gsscale}.
We compare single-view training ($B=1$) against GS-Scale and
batched training against CLM~\cite{zhao2026clm}, retaining each
baseline's native culling, reuse, transfer, and optimizer
policies. Following CLM, we use $B=8$ for Rubble and $B=64$ for Aerial, and use $B=8$ for the remaining four scenes, which have similar image counts to Rubble (Table~\ref{tab:datasets}).
As a throughput and capacity reference, we evaluate GPU-only
gsplat~\cite{ye2025gsplat} with dense Adam.
We also evaluate gradient factorization under GPU-only
SelectiveAdam~\cite{mallick2024taming} (\S\ref{sec:eval-gpu-only}).
Unless stated otherwise, speedups report throughput ratios over
the corresponding offloading baseline on the same workload,
hardware, and batch size.

\para{Hardware.}
Our primary platform pairs an RTX A5000 (24\,GB, PCIe 4.0
$\times16$) with a Ryzen 7 7700X (8 cores, 16 threads) and
64\,GB DDR5 memory.
We also evaluate two PCIe 5.0 $\times16$ platforms with 256\,GB
host memory: System~B (RTX 5080 16\,GB, Xeon w7-3445 with 20
cores/40 threads) and System~C (RTX PRO 6000 Blackwell Max-Q
96\,GB, Xeon 6511P with 16 cores/32 threads).
During prolonged training on Intel platforms, subnormal Adam
moments cause a sharp throughput drop in CLM. For a fair comparison, we enable flush-to-zero (FTZ) for all host optimizers across all three systems.

\begin{figure}[t]
    \centering
    \includegraphics[width=\linewidth]{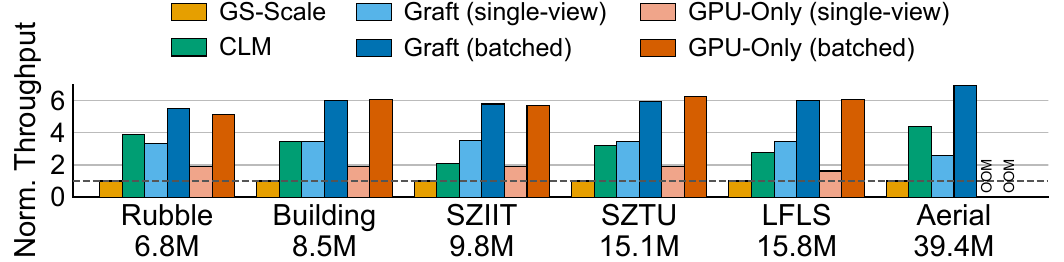}
    \caption{End-to-end training throughput on the RTX A5000,
    normalized to GS-Scale ($B=1$). Batched training uses $B=64$
    on Aerial and $B=8$ elsewhere.}
    \label{fig:eval-e2e-throughput}
\end{figure}

\subsection{End-to-End Training}
\label{sec:eval-e2e}

\para{Training Throughput.}
Figure~\ref{fig:eval-e2e-throughput} compares end-to-end
training throughput across the six large-scale scenes.
\sys{} achieves $2.56$--$3.53\times$ the throughput of GS-Scale
in single-view training ($3.27\times$ geometric mean) and
$1.41$--$2.75\times$ that of CLM in batched training
($1.87\times$ geometric mean).
On the five scenes that fit in GPU memory, batched \sys{}
reaches 95.1--107.2\% of the GPU-only dense-Adam reference,
indicating that most host-offloading latency is hidden behind
GPU computation.
In single-view training, \sys{} outperforms the dense-Adam
reference by $1.74$--$2.12\times$, primarily because deferred
updates skip invisible Gaussians rather than updating every
Gaussian at each step.

\begin{table}[t]
    \centering
    \caption{Rendering quality after 200K image presentations. Baselines: GS-Scale (single-view) and CLM (batched).}
    \label{tab:eval-quality}
    \footnotesize
    \setlength{\tabcolsep}{2pt}
    \renewcommand{\arraystretch}{0.92}
    \begin{tabular*}{\linewidth}
        {@{}l@{\extracolsep{\fill}}rrrrrr@{}}
        \toprule
        & \multicolumn{2}{c}{PSNR ($\uparrow$)}
        & \multicolumn{2}{c}{SSIM ($\uparrow$)}
        & \multicolumn{2}{c}{LPIPS ($\downarrow$)} \\
        \cmidrule(lr){2-3}
        \cmidrule(lr){4-5}
        \cmidrule(lr){6-7}
        Scene
        & Base & \sys{}
        & Base & \sys{}
        & Base & \sys{} \\
        \midrule
        \multicolumn{7}{@{}l}{\textit{Single-view (GS-Scale)}} \\
        Rubble
            & 26.67 & 26.59 & .810 & .809 & .191 & .191 \\
        Building
            & 22.75 & 22.69 & .775 & .773 & .214 & .213 \\
        SZIIT
            & 24.42 & 24.55 & .774 & .775 & .269 & .266 \\
        SZTU
            & 23.47 & 23.49 & .830 & .831 & .177 & .177 \\
        LFLS
            & 22.39 & 22.39 & .718 & .718 & .297 & .297 \\
        Aerial
            & 27.74 & 27.75 & .873 & .875 & .125 & .124 \\
        \midrule
        \multicolumn{7}{@{}l}{\textit{Batched (CLM)}} \\
        Rubble
            & 26.74 & 26.69 & .811 & .810 & .191 & .191 \\
        Building
            & 22.57 & 22.63 & .773 & .773 & .216 & .218 \\
        SZIIT
            & 24.42 & 24.41 & .775 & .773 & .268 & .270 \\
        SZTU
            & 23.50 & 23.59 & .831 & .830 & .177 & .179 \\
        LFLS
            & 22.52 & 22.50 & .720 & .717 & .295 & .298 \\
        Aerial
            & 27.75 & 27.76 & .874 & .874 & .124 & .124 \\
        \bottomrule
    \end{tabular*}
\end{table}

\para{Rendering Quality.}
Table~\ref{tab:eval-quality} confirms that offloading factorized
gradients and reconstructing them on the host preserves rendering
quality. Across all six scenes and both training modes after 200,000 image presentations, \sys{} matches both offloading baselines, with maximum absolute differences of 0.13\,dB in PSNR, 0.003 in SSIM, and 0.003 in LPIPS.

\begin{figure}[t]
    \centering
    \begin{subfigure}{\linewidth}
        \centering
        \includegraphics[width=1.0\linewidth]{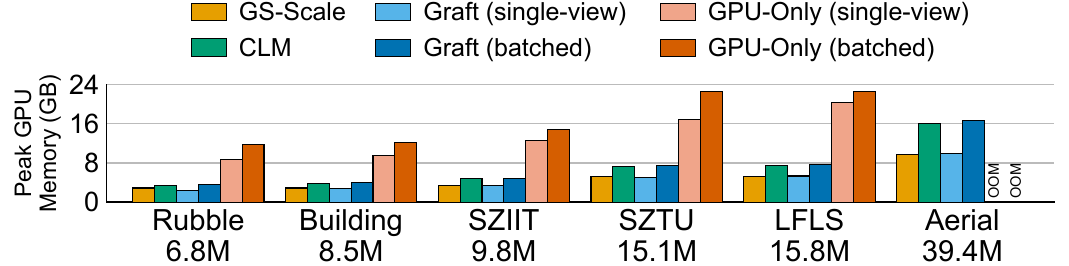}
        \caption{Peak GPU reserved memory usage.}
        \label{fig:eval-e2e-gpu-memory}
    \end{subfigure}
    \\
    \begin{subfigure}{\linewidth}
        \centering
        \includegraphics[width=1.0\linewidth]{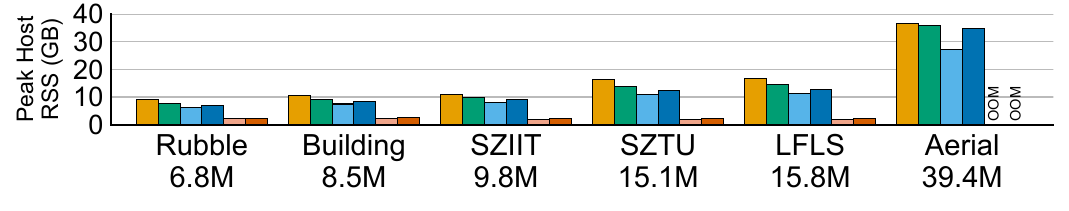}
        \caption{Peak host resident set size (RSS).}
        \label{fig:eval-e2e-host-memory}
    \end{subfigure}
    \caption{Peak memory on the RTX A5000 (24\,GB).}
    \label{fig:eval-e2e-memory}
\end{figure}

\para{Memory Usage.}
Figure~\ref{fig:eval-e2e-memory} shows peak GPU memory and host
RSS on the RTX A5000 (24\,GB).
Across the five scenes that fit in GPU memory, \sys{} reduces
peak GPU memory by 70.2--73.8\% in single-view training and
66.4--68.5\% in batched training.
On Aerial (39.4M Gaussians), where GPU-only training runs out
of memory, \sys{} requires only 10.0\,GB at $B=1$ and 16.6\,GB
at $B=64$.
Compared with existing offloading systems, \sys{} achieves
higher throughput with comparable GPU memory usage and lower
host RSS (25.6--32.0\% lower than GS-Scale and 2.8--12.7\%
lower than CLM) by avoiding intermediate full-gradient buffers
(\S\ref{sec:design-reconstruction}) and separate restoration
buffers (\S\ref{sec:design-interbatch}).

\subsection{Ablation Study and Latency Breakdown}
\label{sec:eval-comm}

\begin{table}[t]
    \centering
    \caption{Cumulative ablation on the RTX A5000.
    Tail and Restore denote exposed CPU tail and SH restoration
    time, respectively (gradient D2H for CLM).
    Other denotes the remaining batch execution time.
    All configurations use SM-based transfers except
    \sys{} (DMA).}
    \label{tab:clm-ablation}
    \footnotesize
    \setlength{\tabcolsep}{2pt}
    \begin{tabular*}{\columnwidth}
        {@{\extracolsep{\fill}}lrrrrr@{}}
        \toprule
        \textbf{Config.}
        & \textbf{img/s}
        & \textbf{Speedup}
        & \textbf{Other}
        & \textbf{Tail}
        & \textbf{Restore} \\
        & & & (ms) & (ms) & (ms) \\
        \midrule
        \multicolumn{6}{@{}l}{\textit{Rubble (6.8M, $B=8$)}} \\
        CLM
            & 25.9 & $1.00\times$ & 249.5 & 53.9 & 5.0 \\
        +Deferred
            & 25.4 & $0.98\times$ & 245.3 & 28.0 & 40.8 \\
        +Fact.\ Offload (\S\ref{sec:design-factorization}, \S\ref{sec:design-stream})
            & 28.9 & $1.12\times$ & 216.7 & 30.0 & 29.0 \\
        +Fused (\S\ref{sec:design-reconstruction})
            & 31.3 & $1.21\times$ & 217.4 & 6.5 & 30.6 \\
        +Forward (\S\ref{sec:design-interbatch})
            & 35.0 & $1.35\times$ & 218.3 & 0.0 & 8.9 \\
        \textbf{\sys{} (DMA, \S\ref{sec:impl})}
            & \textbf{36.2} & \textbf{1.40$\times$}
            & 213.0 & 0.0 & 6.6 \\
        \midrule
        \multicolumn{6}{@{}l}{\textit{Aerial (39.4M, $B=64$)}} \\
        CLM
            & 24.4 & $1.00\times$ & 2560.2 & 0.0 & 43.4 \\
        +Deferred
            & 23.0 & $0.94\times$ & 2540.6 & 0.0 & 218.1 \\
        +Fact.\ Offload (\S\ref{sec:design-factorization}, \S\ref{sec:design-stream})
            & 27.0 & $1.11\times$ & 2152.8 & 40.4 & 156.5 \\
        +Fused (\S\ref{sec:design-reconstruction})
            & 28.0 & $1.15\times$ & 2126.3 & 0.0 & 149.7 \\
        +Forward (\S\ref{sec:design-interbatch})
            & 28.5 & $1.17\times$ & 2226.1 & 0.0 & 2.0 \\
        \textbf{\sys{} (DMA, \S\ref{sec:impl})}
            & \textbf{29.3} & \textbf{1.20$\times$}
            & 2158.3 & 0.0 & 2.3 \\
        \bottomrule
    \end{tabular*}
\end{table}

\begin{figure}[t]
    \centering
    \includegraphics[width=0.9\linewidth]
        {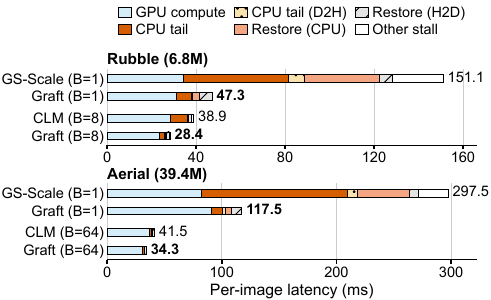}
    \caption{Per-image latency breakdown on Rubble (6.8M) and Aerial
(39.4M) via Nsight Systems on RTX A5000 (numbers: total ms/img).}
    \label{fig:eval-breakdown}
\end{figure}

We isolate the contribution of each mechanism through
cumulative ablation (Table~\ref{tab:clm-ablation}) and
execution-time breakdown (Figure~\ref{fig:eval-breakdown}).
Both experiments use the training configurations from
Figure~\ref{fig:eval-e2e-throughput} on fixed checkpoints of
Rubble (6.8M Gaussians) and Aerial (39.4M Gaussians) with
densification disabled.

\para{Deferred Updates.}
Adding GS-Scale's deferred updates directly to CLM (+Deferred)
reduces host optimizer work but introduces synchronous SH
restoration overhead.
On Rubble, restoration latency outweighs the shorter CPU tail;
on Aerial, CLM already hides host updates.
As a result, throughput drops to $0.98\times$ on Rubble and
$0.94\times$ on Aerial relative to CLM, showing that deferred
updates alone are insufficient.

\para{Factorized Offloading and Fused Host Updates.}
Factorized offloading (+Fact.\ Offload) reduces D2H traffic
and GPU interference while allowing host work to start during
backward rasterization.
This improves throughput over +Deferred by 14.0\% on Rubble
and 17.5\% on Aerial.
However, the shorter GPU execution leaves less time to hide
host updates, increasing the exposed CPU tail to 30.0 and
40.4\,ms, respectively.
Fusing gradient reconstruction and accumulation into host Adam
(+Fused) avoids intermediate full-gradient materialization,
cutting the exposed CPU tail to 6.5\,ms on Rubble and to 0.0\,ms
on Aerial.
Together, these mechanisms achieve $1.21\times$ and $1.15\times$
the throughput of CLM, though SH restoration latency remains
exposed.

\para{Cross-Batch Pipelining and Copy-Engine Transfers.}
SH-independent forward execution and first-use-ordered SH
restoration (+Forward) extend overlap across batch boundaries
(\S\ref{sec:design-interbatch}).
This removes the remaining CPU tail on Rubble and cuts exposed
SH restoration latency from 30.6 to 8.9\,ms on Rubble and from
149.7 to 2.0\,ms on Aerial.
Finally, switching to copy-engine D2H transfers (\S\ref{sec:impl})
adds another 3.5\% throughput on Rubble and 3.1\% on Aerial.
The complete system reaches $1.40\times$ and $1.20\times$ the
throughput of CLM, with most gains coming from the proposed
dataflow and scheduling mechanisms.

\para{Latency Breakdown.}
Figure~\ref{fig:eval-breakdown} confirms that \sys{} overlaps
both host updates and SH restoration with GPU computation.
On Rubble ($B=8$), exposed non-GPU time decreases from 10.4 to
4.8\,ms/img.
The gains are even larger in single-view training ($B=1$),
where \sys{} cuts exposed non-GPU time by 86.0\% on Rubble and
87.8\% on Aerial, reducing total per-image latency from 151.1
to 47.3\,ms and from 297.5 to 117.5\,ms, respectively.

\subsection{Performance Analysis}
\label{sec:eval-analysis}

We examine how \sys{} scales with batch and model sizes
(\S\ref{sec:eval-batch}) and quantify its efficiency in
gradient offloading (\S\ref{sec:eval-bundle}) and host updates
(\S\ref{sec:eval-host}).

\begin{figure}[t]
    \centering
    \begin{subfigure}{\linewidth}
        \centering
        \includegraphics[width=0.90\linewidth]{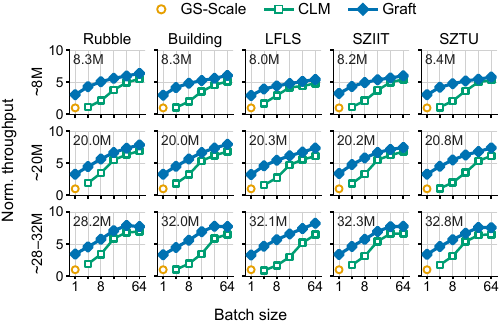}
        \caption{Scaling across batch sizes and model sizes.}
        \label{fig:eval-batch-sweep-a}
    \end{subfigure}
    \\
    \begin{subfigure}{\linewidth}
        \centering
        \includegraphics[width=\linewidth]{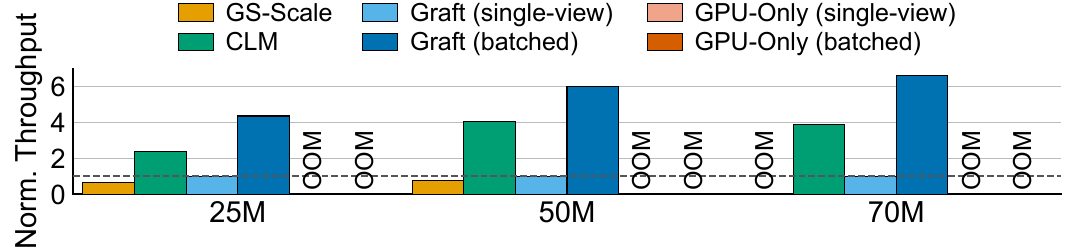}
        \caption{Scaling to larger models on BigCity scene.}
        \label{fig:eval-batch-sweep-b}
    \end{subfigure}
    \caption{Throughput across batch and model sizes on the RTX A5000, normalized per scale to (a) GS-Scale ($B=1$) and (b) \sys{} ($B=1$). In (b), $B=1$ compares against GS-Scale and $B=64$ against CLM (OOM: host for GS-Scale, GPU for GPU-only).}
    \label{fig:eval-batch-sweep}
\end{figure}

\subsubsection{Scaling with Batch Size and Model Size}
\label{sec:eval-batch}

Five of the six scenes in Figure~\ref{fig:eval-e2e-throughput}
fit in GPU memory on the RTX A5000.
To evaluate \sys{} under tighter memory constraints, we test
three model sizes for each of these five scenes: roughly 8M
Gaussians that fit in GPU memory, plus 20M and 28--32M
Gaussians that exceed GPU capacity.
We sweep batch sizes across all 15 checkpoints, running 1,000
optimizer steps ($1{,}000 \times B$ image presentations) per
configuration with densification disabled.
As shown in Figure~\ref{fig:eval-batch-sweep-a}, \sys{}
consistently outperforms CLM across batch and model sizes,
achieving geometric-mean speedups of $3.2\times$ at $B=4$ and
$2.1\times$ at $B=8$.
Although gains narrow as batch size increases, \sys{} still
delivers $1.1$--$1.3\times$ the throughput of CLM at $B=64$.

We further evaluate larger models of 25M, 50M, and 70M
Gaussians on BigCity
(Figure~\ref{fig:eval-batch-sweep-b}).
GPU-only training exhausts GPU memory at all three scales, and
GS-Scale exhausts host memory at 70M Gaussians.
In contrast, \sys{} trains successfully at all three scales,
achieving $1.49$--$1.83\times$ the throughput of CLM at
$B=64$.

\subsubsection{Gradient Offloading Efficiency}
\label{sec:eval-bundle}

\begin{figure}[t]
    \centering
    \includegraphics[width=1.0\linewidth]{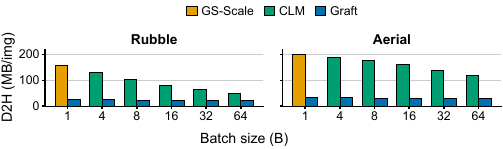}
    \caption{GPU-to-host gradient volume per training image.
    \sys{}'s volume includes slot indices and row IDs
    (\S\ref{sec:design-factorization}).
    GS-Scale supports single-view training ($B=1$) only.}
    \label{fig:eval-d2h}
\end{figure}

\begin{figure}[t]
    \centering
    \begin{subfigure}[t]{0.45\columnwidth}
        \centering
        \includegraphics[width=\linewidth]{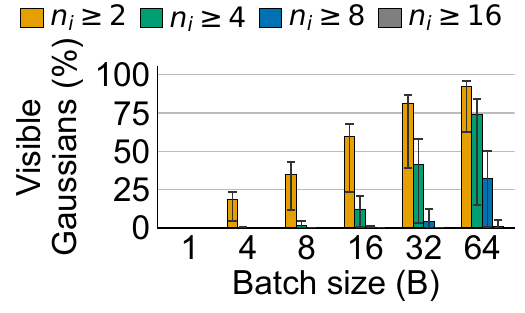}
        \caption{Intra-batch Gaussian reuse.}
        \label{fig:reuse}
    \end{subfigure}\hfill
    \begin{subfigure}[t]{0.45\columnwidth}
        \centering
        \includegraphics[width=\linewidth]{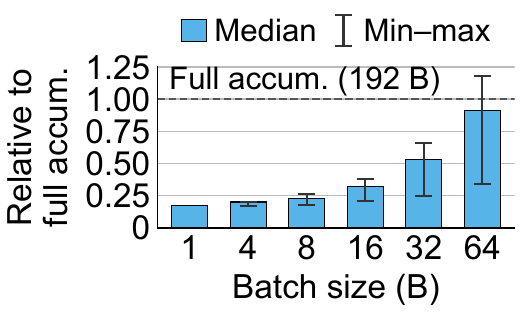}
        \caption{Relative gradient traffic.}
        \label{fig:factorized-ratio}
    \end{subfigure}
    \caption{Impact of intra-batch reuse on gradient traffic:
    (a) fraction of visible Gaussians accessed by $n_i\ge$2--16
    views/batch; (b) factorized traffic ($(28R+4U)$\,B) relative to
    ideal per-batch full-gradient accumulation ($192U$\,B).}
\end{figure}

\para{Gradient Transfer Volume.}
Figure~\ref{fig:eval-d2h} shows that \sys{} cuts GPU-to-host
gradient traffic on Rubble by 83.7\% relative to GS-Scale, and
by 76.6\% ($B=8$) and 53.3\% ($B=64$) relative to CLM.
At $B=8$, per-image gradient traffic drops from 104.5 to
24.5\,MB.

To see how Gaussian reuse affects these savings, we analyze 16
checkpoints, combining the 15 from
Figure~\ref{fig:eval-batch-sweep-a} with the Aerial checkpoint
from \S\ref{sec:eval-e2e}.
Factorized offloading transfers less data than ideal
full-gradient accumulation whenever mean reuse $R/U$ is below
6.7 (\S\ref{sec:design-factorization}).
As batch size grows, higher reuse (Figure~\ref{fig:reuse})
lowers median savings over ideal accumulation from 76.4\% at
$B=8$ to 8.1\% at $B=64$ (Figure~\ref{fig:factorized-ratio}),
yet factorization still wins in 12 of the 16 checkpoints at
$B=64$.
Moreover, the full-gradient baseline is only an idealized lower
bound. In practice, CLM accumulates gradients only across consecutive micro-batches and re-transfers a Gaussian across visibility gaps.
As a result, \sys{} transfers less data than CLM across all
evaluated configurations, including Rubble at $B=64$.

\begin{table}[t]
    \centering
    \caption{Per-view gradient transfer timeline on Rubble
    (6.8M Gaussians, $B=8$), measured in milliseconds from the
    start of backward rasterization.}
    \label{tab:gradient_readiness}
    \footnotesize
    \setlength{\tabcolsep}{2pt}
    \renewcommand{\arraystretch}{1.05}
    \begin{tabular*}{\columnwidth}
        {@{\extracolsep{\fill}}lrrr@{}}
        \toprule
        System
        & \makecell[r]{D2H\\start}
        & \makecell[r]{Half of gradients\\on host}
        & \makecell[r]{Raster BWD\\ends} \\
        \midrule
        CLM    & 31.2 & --   & 29.8 \\
        \sys{} & 1.7  & 24.1 & 26.9 \\
        \bottomrule
    \end{tabular*}
\end{table}

\para{Progressive Gradient Offloading.}
Beyond reducing transfer volume, \sys{} streams gradients to the
host during backward rasterization using per-Gaussian completion
tracking (\S\ref{sec:design-stream}).
As shown in Table~\ref{tab:gradient_readiness}, \sys{} begins
offloading 1.7\,ms into backward rasterization, whereas CLM
starts at 31.2\,ms, after backward finishes at 29.8\,ms.
In \sys{}, half of the gradients reach the host by 24.1\,ms,
before backward ends at 26.9\,ms, widening the overlap window
between host updates and GPU computation.

We also evaluate bundle-size sensitivity on Rubble (28.2M
Gaussians, $B=8$).
Throughput stays within 0.8\% of the default across bundle sizes
from 32K to 1M, with modest drops at 16K (2.2\%) and 4M (3.5\%).
We default to 64K to keep GPU staging buffers compact.

\subsubsection{Host Update Efficiency}
\label{sec:eval-host}

\begin{table}[t]
    \centering
    \caption{Host update costs. Each entry reports
    baseline / \sys{}, where the baseline is GS-Scale
    for $B=1$ and CLM otherwise.}
    \label{tab:dram_traffic}
    \footnotesize
    \setlength{\tabcolsep}{2pt}
    \renewcommand{\arraystretch}{1.05}
    \begin{tabular*}{\columnwidth}
        {@{}l@{\extracolsep{\fill}}rrrr@{}}
        \toprule
        \textbf{Scene ($B$)}
        & \shortstack{\textbf{Updates}\\(M/batch)}
        & \shortstack{\textbf{DRAM}\\(GB/img)}
        & \shortstack{\textbf{Batch time}\\(ms)}
        & \shortstack{\textbf{Update}\\(ns/Gaussian)} \\
        \midrule
        Rubble (1)
        & 1.0/1.0
        & 5.2/\textbf{2.1}
        & 55.5/\textbf{29.3}
        & 55.4/\textbf{29.3} \\

        Rubble (8)
        & 6.8/\textbf{4.2}
        & 1.9/\textbf{1.1}
        & 241.0/\textbf{131.7}
        & 35.6/\textbf{31.4} \\
        \addlinespace[2pt]

        Aerial (1)
        & 2.4/2.4
        & 11.8/\textbf{5.3}
        & 142.6/\textbf{75.2}
        & 60.6/\textbf{32.0} \\

        Aerial (64)
        & 39.4/\textbf{31.0}
        & 1.6/\textbf{1.2}
        & 1413.2/\textbf{1182.1}
        & \textbf{35.8}/38.2 \\
        \bottomrule
    \end{tabular*}
\end{table}

Factorized offloading lowers GPU computation and D2H traffic
but shifts gradient reconstruction to the host.
Table~\ref{tab:dram_traffic} quantifies the resulting host DRAM
traffic and update latency.

\para{Single-View Training.}
At $B=1$, \sys{} and GS-Scale update the same number of
Gaussians.
Despite host-side reconstruction, \sys{} reduces host DRAM
traffic by 54.8--60.0\% and nearly halves per-Gaussian update
latency on both scenes.
These gains come from avoiding intermediate full-gradient
materialization (\S\ref{sec:design-reconstruction}) and separate
SH restoration buffers (\S\ref{sec:design-interbatch}).

\para{Batched Training.}
In batched training, deferred updates also reduce the number of
Gaussians updated per batch.
On Rubble ($B=8$), \sys{} cuts updates from 6.8M to 4.2M and
batch update time by 45.4\%.
Even on Aerial ($B=64$), where per-Gaussian latency is slightly
higher than CLM (38.2 vs.\ 35.8\,ns), updating 21.4\% fewer
Gaussians reduces total batch update time by 16.4\%.
Across both batched workloads, \sys{} cuts host DRAM traffic by
25.9--40.7\% relative to CLM, lowering overall host update costs
despite host-side reconstruction.

\subsection{Generality}
\label{sec:eval-generality}

We evaluate \sys{} across hardware platforms
(\S\ref{sec:eval-hardware}) and test gradient factorization in
GPU-only training across splatting variants and optimizer
policies (\S\ref{sec:eval-gpu-only}).

\begin{figure}[t]
    \centering
    \begin{subfigure}{\linewidth}
        \centering
        \includegraphics[width=\linewidth]{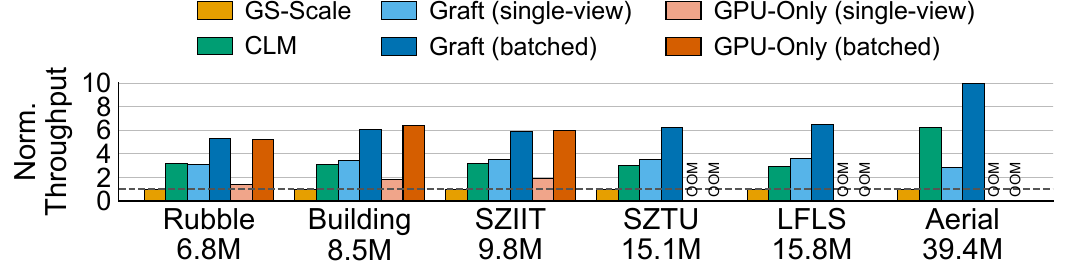}
        \caption{System B (RTX 5080, 16\,GB).}
        \label{fig:eval-platform-b}
    \end{subfigure}
    \\
    \begin{subfigure}{\linewidth}
        \centering
        \includegraphics[width=\linewidth]{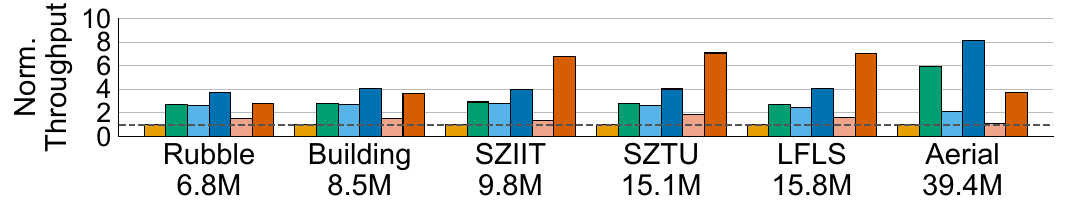}
        \caption{System C (RTX PRO 6000 Max-Q, 96\,GB).}
        \label{fig:eval-platform-c}
    \end{subfigure}
    \caption{Training throughput across hardware platforms,
    normalized to GS-Scale for each platform and scene.}
    \label{fig:eval-platforms}
\end{figure}

\subsubsection{Performance Across Hardware Platforms}
\label{sec:eval-hardware}

Figure~\ref{fig:eval-platforms} shows that \sys{} maintains its
throughput advantage on both PCIe~5.0 platforms.
On System~B (16\,GB RTX 5080), \sys{} achieves $2.8$--$3.6\times$
the throughput of GS-Scale and $1.6$--$2.2\times$ that of CLM,
while training scenes that exceed GPU memory in GPU-only mode.
On System~C (96\,GB RTX PRO 6000 Max-Q), \sys{} achieves
$2.1$--$2.8\times$ and $1.4$--$1.5\times$ the throughput of
GS-Scale and CLM, respectively.
Thus, \sys{}'s gains hold across CPU/GPU architectures,
memory capacities, and PCIe generations.

\begin{table}[t]
    \centering
    \caption{GPU-only training on RTX A5000: throughput (img/s) /
    peak GPU memory (GB). gsplat~\cite{ye2025gsplat} and 2DGS use
    Rubble (8.3M); 4DGS uses N3V \texttt{cook\_spinach} (3.5M).
    +Fused adds fused gradient reconstruction.}
    \label{tab:gpu-only}
    \setlength{\tabcolsep}{3pt}
    \resizebox{\columnwidth}{!}{%
    \begin{tabular}{@{}lrrrrr@{}}
        \toprule
        &
        & \multicolumn{2}{c}{Deferred}
        & \multicolumn{2}{c}{SelectiveAdam} \\
        \cmidrule(lr){3-4}
        \cmidrule(lr){5-6}
        Setting & Dense Adam
                & Base & +Fused
                & Base & +Fused \\
        \midrule
        gsplat ($B=1$)
            & 10.4 / 8.5
            & 18.9 / 8.2
            & \textbf{21.3 / 6.5}
            & 24.9 / 8.1
            & \textbf{30.9 / 6.5} \\
        gsplat ($B=8$)
            & 26.0 / 13.1
            & 29.2 / 13.1
            & \textbf{34.3 / 10.6}
            & 32.8 / 12.7
            & \textbf{38.6 / 10.2} \\
        2DGS ($B=1$)
            & 6.4 / 10.6
            & 8.5 / 10.7
            & \textbf{9.5 / 7.9}
            & 10.2 / 10.6
            & \textbf{12.5 / 7.9} \\
        4DGS ($B=4$)
            & 10.0 / 13.7
            & 11.3 / 13.7
            & \textbf{12.2 / 8.4}
            & 12.1 / 13.7
            & \textbf{14.2 / 8.4} \\
        \bottomrule
    \end{tabular}%
    }
\end{table}

\subsubsection{Generality Across Splatting Variants and Optimizers}
\label{sec:eval-gpu-only}

Gradient factorization is also effective without host offloading,
as it avoids materializing full per-view appearance gradients in
GPU memory.
Appearance gradients in 3DGS~\cite{ye2025gsplat} and
2DGS~\cite{huang20242d} share the same outer-product structure
between the SH basis and the color gradient. The SH representation in 4DGS~\cite{yang2024real} preserves this structure with an additional temporal modulation of the basis.
We therefore apply fused gradient reconstruction directly to GPU
optimizers across these variants (\S\ref{sec:design-reconstruction}).

Table~\ref{tab:gpu-only} evaluates this optimization under two
optimizer policies.
Deferred updates~\cite{lee2026gsscale} preserve dense Adam
semantics, whereas SelectiveAdam~\cite{mallick2024taming} skips
updates to invisible Gaussians.
Across all configurations, fusion improves throughput by
8.0--17.5\% over deferred updates and 17.4--24.1\% over
SelectiveAdam, while reducing peak GPU memory by 1.6--5.3\,GB.
Thus, gradient factorization generalizes beyond host offloading,
3DGS, and a single optimizer policy.
\section{Discussion}
\label{sec:discussion}

\para{Hybrid Gradient Representation.}
As analyzed in \S\ref{sec:design-factorization}, transferring
an accumulated full SH gradient uses fewer bytes when a
Gaussian appears in seven or more views within a batch.
We evaluated a hybrid scheme that accumulates full gradients
for these high-reuse Gaussians while keeping factorized
gradients for the rest.
On Rubble (6.8M Gaussians, $B=64$), this hybrid approach cuts
D2H traffic by 28.3\%, yet lowers training throughput by
12.0\% and adds 1.5\,GB of peak pinned host memory.
Although D2H volume decreases, performing hybrid full-gradient
accumulation on the GPU increases GPU contention, outweighing
the communication savings once transfers are overlapped.
\sys{} therefore adopts a uniform factorized representation.
\section{Related Work}
\label{sec:related}

\para{Large-Scale 3DGS Training.}
VastGaussian, CityGaussian, and Hierarchical 3DGS partition
large scenes spatially~\cite{lin2024vastgaussian,liu2024citygaussian,kerbl2024hierarchical},
while Grendel distributes training across GPUs~\cite{zhao2025grendel}.
These approaches are orthogonal to single-GPU host offloading
and can be combined with \sys{}.
On a single GPU, CLM and GS-Scale offload SH coefficients and
optimizer states using intra-batch reuse and inter-batch
deferral~\cite{zhao2026clm,lee2026gsscale}, respectively, but
both transfer full SH gradients and synchronize at coarse
boundaries.
In contrast, \sys{} offloads factorized gradients and preserves
exact dense-Adam semantics by retaining coefficient-wise
moments and batch-gradient accumulation, avoiding stale updates
or the algorithmic approximations of TideGS~\cite{zhong2026tidegs}
and decoupled optimization~\cite{ding2026decouple}.

\para{Optimizer Offloading.}
ZeRO-Offload, ZeRO-Infinity, Deep Optimizer States, and Ratel
overlap host optimizer updates with neural-network layer
execution~\cite{ren2021zerooffload,rajbhandari2021zero,Maurya2024deepOptStates,liao2025ratel},
while GreedySnake and ReplayOpt relax update or
state-restoration timing~\cite{yin2025greedysnake,bang2026replayopt}.
In 3DGS, however, dependencies vary per Gaussian and per view
rather than per layer.
\sys{} addresses this structure by tracking per-Gaussian tile
completion for early offloading, restoring deferred SH
coefficients in-place in first-use order, and deferring moment
restoration to host Adam.

\para{Sparse Access and Gradient Communication.}
Prior work optimizes sparse embedding training by exploiting
predictable access patterns and restructuring gradient
aggregation~\cite{agarwal2023bagpipe,kwon2022scratchpipe,mohoney2021marius,kwon2021tensorcasting}.
In Gaussian splatting, parameter demand is governed by
view-dependent visibility, whereas gradient readiness depends
on the completion of contributing tiles.
\sys{} leverages these properties to schedule SH transfers
ahead of rendering and identify communication-ready gradients
during backward rasterization.
\section{Conclusion}
\label{sec:conclusion}

We presented \sys{}, a host-offloading system for large-scale
3DGS training that aligns gradient representation and scheduling
granularity with per-Gaussian data dependencies.
By offloading compact factorized gradients, fusing reconstruction
into host Adam, and pipelining transfers and restoration across
view and batch boundaries, \sys{} removes the communication and
synchronization bottlenecks of prior offloading systems.
Across six large-scale scenes, \sys{} achieves geometric-mean
speedups of $3.27\times$ over GS-Scale ($B=1$) and $1.87\times$
over CLM (batched) while preserving rendering quality,
maintaining comparable GPU memory, and cutting peak host RSS by
25.6--32.0\% over GS-Scale and 2.8--12.7\% over CLM.
These gains hold across scene scales, batch sizes, and hardware
platforms, and fused factorized reconstruction also improves
throughput and lowers GPU memory usage in GPU-only training
across 3DGS, 2DGS, and 4DGS.

{\footnotesize
    \bibliographystyle{plain}
    \bibliography{references}
}

\end{document}